\documentclass[runningheads]{llncs}
\usepackage[T1]{fontenc}
\usepackage{graphicx,verbatim,booktabs}
\usepackage[table]{xcolor}
\usepackage[hidelinks,colorlinks=true]{hyperref}
\definecolor{scoutTint}{HTML}{D8EBF7}
\definecolor{scoutLight}{HTML}{EAF4FA}
\definecolor{scoutBlue}{HTML}{005887}

\begin{document}
\title{SCOUT: Task-Driven Robotic Ultrasound Scanning for Anatomical Target Localization}
\titlerunning{SCOUT: Sequential Cross-modal Observation for Ultrasound Targeting}

\author{Guohao Huo$^{1}$,
Zeyu Zhang$^{2}$\thanks{Project lead. $^{\dag}$Corresponding author: bjdxtanghao@gmail.com.},
Jia Li$^{3}$,
Hao Tang$^{2\dag}$}

\authorrunning{Guohao Huo et al.}

\institute{$^{1}$HKUST(GZ)\quad
$^{2}$School of Computer Science, Peking University\\
$^{3}$Xuanwu Hospital of Capital Medical University}
    
\maketitle              %
\begin{abstract}
A robot localizing a lumbar vertebra under a limited acquisition budget must choose each probe motion before it can see the candidate images. A clear view may repeat a boundary already observed and do little to reduce localization error. We introduce \textbf{S}equential \textbf{C}ross-modal \textbf{O}bservation for \textbf{U}ltrasound \textbf{T}argeting (\textbf{SCOUT}), which uses a fixed localizer to estimate an L4 reference point from tracked ultrasound images. Offline, we replay alternative next views from dense scans and label each by the signed reduction in error from the same starting estimate. A geometric scorer learns to rank motions before acquisition from pose history, candidate pose and slice overlap. In internal cross-fitting over 12 simulated lumbar anatomies, replacing contrast supervision with gain supervision reduced mean error at a six-observation budget from 43.39 to 40.20\,mm, while atlas guidance achieved 37.38\,mm. In online simulation at 12 shared starting poses across three of these anatomies, mean errors were 37.07\,mm for SCOUT, 46.30\,mm for random scanning and 41.77\,mm for atlas guidance. These results support gain supervision for coarse localization and show that its advantage over a spatial prior depends on the evaluation protocol.
\href{https://github.com/AIGeeksGroup/SurgKit}{Code} \&
\href{https://aigeeksgroup.github.io/SurgKit}{Website}.
\end{abstract}

\section{Introduction}
A robotic ultrasound probe images the lumbar spine one slice at a time. Tracking places the slices in a common frame so that a robot can combine partial views to locate the fourth lumbar vertebra (L4)~\cite{r516,r716,r517}. With a limited acquisition budget, the choice of motion matters. After a bright bone surface comes into view, a small translation may reproduce the same boundary, whereas a tilt may reveal another part of the vertebra through a narrower acoustic window~\cite{r1604,gobl}.

Image clarity alone says little about what a view adds to the current estimate. A sharp but redundant boundary can reinforce an existing error. Even if the robot could assess the clarity of each alternative, it would first have to acquire the candidate images, spending the budget it needs to allocate. The resulting challenge is to learn which feasible motion is likely to improve localization using only information available before acquisition.

Dense tracked scans allow us to compare these alternatives offline. We hold the localizer fixed, start from one observation history and replay each possible next view in turn. Comparing the updated estimates with the same L4 reference gives a training label for every motion. SCOUT learns the relative ordering of these labels from pose geometry, which is available before the probe moves.

\noindent\textbf{Our contributions are threefold.}
\begin{itemize}
\item \textbf{Supervision.} We define view value as the signed error reduction of a fixed localizer and generate labels by replaying alternatives from a shared history.
\item \textbf{Selection.} We learn to rank motions from pose history, candidate pose and slice overlap before acquiring the next image.
\item \textbf{Evaluation.} Matched comparisons and online simulation test gain supervision and the roles of history and spatial priors. In internal cross-fitting, the reported mean errors differ by \textbf{3.19\,mm} in favor of gain over contrast.
\end{itemize}

\section{Related Work}
\noindent\textbf{Lumbar localization.}
Locating an interspinous space and identifying its vertebral level require different evidence~\cite{r516,r514,r500}. Ultrasound methods detect landmarks~\cite{r524,r1300}, segment bone~\cite{r1604,r400,r1614} or infer levels from spinous process shape~\cite{r517}. CT supports registration~\cite{r421} and comparison of robotic and handheld scans~\cite{r409}. Calibration of freehand~\cite{r704,r707,r717} and robotic probes~\cite{r14,r17,r2609} aligns slices for reconstruction~\cite{r716,plus,r706,r702,r710}. We use this geometry to estimate a vertebral reference point and assess level agreement separately.

\noindent\textbf{Robotic ultrasound guidance.}
Scanners~\cite{r0,r1,r5} maintain contact~\cite{r6,r10,r15}, compensate for motion~\cite{r1101} and guide the probe through planning~\cite{gobl,r112,r9} or visual servoing~\cite{r201,r202,r2202,r2205}. Demonstrations~\cite{r103,r123}, gaze~\cite{r208} and learned placement~\cite{r105} guide acquisition, while spine scanners revisit landmarks~\cite{r402} or fuse sensors~\cite{r108}. Standard planes~\cite{r300,r303}, image quality~\cite{r1500,r1503,r1507} and acoustic confidence~\cite{r1104,r1108,r1115} provide visual objectives. Learned policies~\cite{r1908,r1909} seek cardiac~\cite{r1907}, bladder~\cite{r1917}, spinal~\cite{li} or carotid views~\cite{schueler}. SCOUT asks how much the next view changes localization error given the views already acquired.

\noindent\textbf{Task-driven view selection.}
Active vision~\cite{r809} selects observations for coverage~\cite{r902,r901,r909}, pose estimation~\cite{r904} or grasping~\cite{r911}. Ultrasound systems localize instruments~\cite{r106,r29} and reduce tracking uncertainty~\cite{renfrew}. Tracking confidence can increase even when the estimated point is wrong. Prior work studies action selection~\cite{navr,vlar} and simulator construction and alignment~\cite{universe,twin}. We use ultrasound simulation~\cite{r607,r616,r619} to measure changes in localization error and SonoGym~\cite{sonogym} to test the resulting decisions at reached poses.

\section{Method}
\begin{figure}[tb]
\centering
\includegraphics[width=\linewidth]{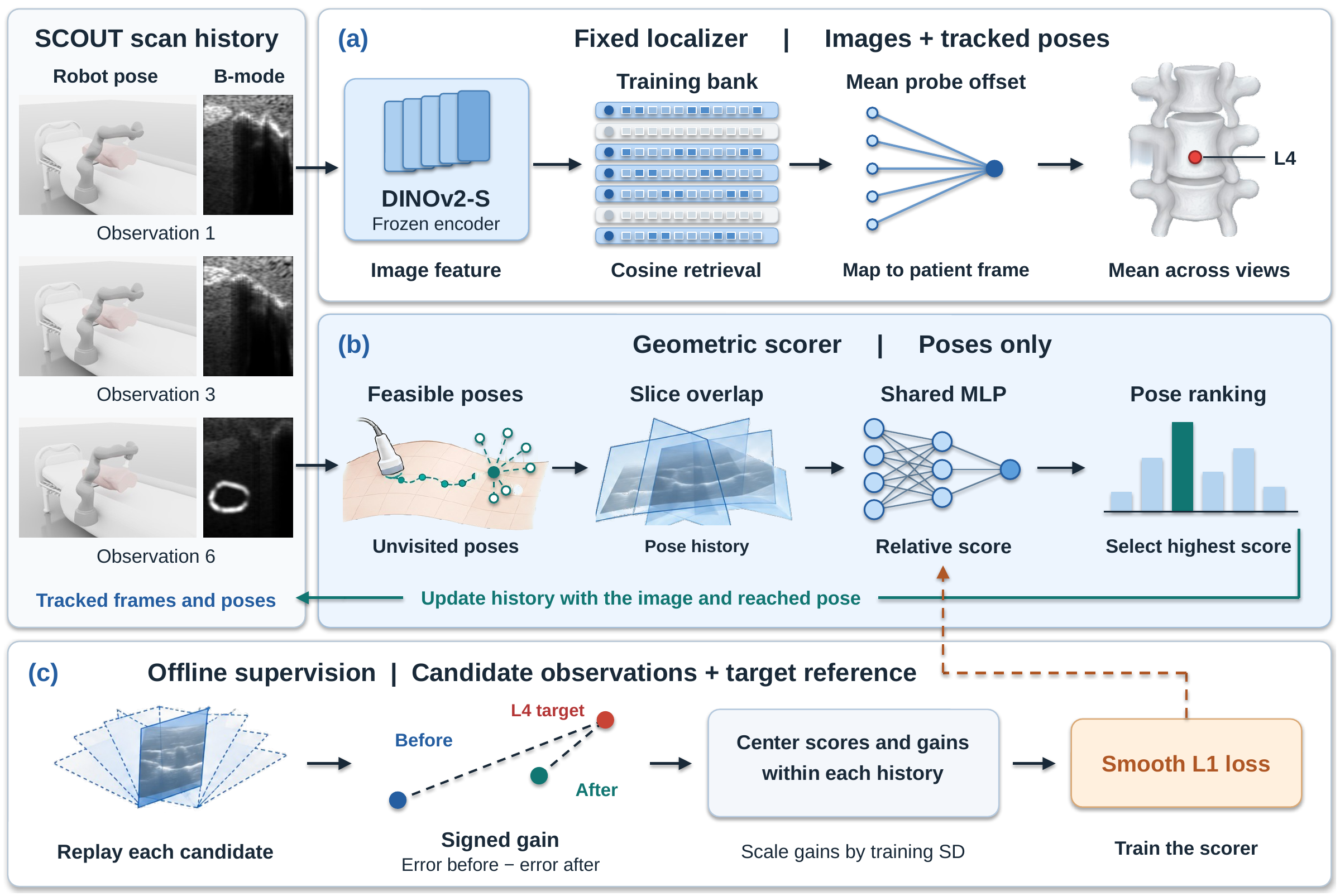}
\caption{Information flow in SCOUT. (a) Images enter the fixed localizer after acquisition. (b) Only pose geometry enters the scorer. (c) Candidate observations and the target reference provide offline supervision.}\label{fig:overview}
\end{figure}

\noindent\textbf{Overview.}
The \emph{fixed localizer} estimates L4 from images and tracked poses (Fig.~\ref{fig:overview}a). \emph{Offline supervision} compares its errors after adding alternative observations to the same history (Fig.~\ref{fig:overview}c). The \emph{geometric scorer} ranks motions from poses alone before acquisition (Fig.~\ref{fig:overview}b).

\subsection{Task and fixed localization estimator}
We define $x^*$ as the mean of the unique L4 mesh vertices in patient coordinates. This point serves as a coarse reference without clinical landmark validation. The full history $H_t=((I_i,T_i))_{i=1}^t$ pairs B-mode images with measured poses $T_i=(R_i,p_i)$ mapping probe to patient coordinates. Under an observation budget $B$, we seek to minimize $\|\hat{x}_t-x^*\|_2$ at the final estimate $\hat{x}_t$, $t\leq B$.

A frozen encoder~\cite{oquab} embeds each acquired image. Each training view $j$ stores its embedding and the target offset $d_j=R_j^{\mathsf T}(x^*_j-p_j)$ in probe coordinates. For $I_i$ we retrieve the $k$ nearest embeddings $N_k(I_i)$ by cosine similarity, transform their mean offset to obtain a point $z_i$ and average the points,
\begin{equation}
 z_i=p_i+R_i\,\frac{1}{k}\sum_{j\in N_k(I_i)}d_j,
 \qquad \hat{x}_t=\frac{1}{t}\sum_{i=1}^{t}z_i .
\end{equation}
We exclude the query anatomy from retrieval when generating training labels. All policies within a split share the encoder, bank and fusion rule. Holding the localizer fixed allows acquisition strategies to be compared under a common estimator.

\subsection{Offline supervision from localization gain}
We construct a graph of probe motions from the body surface before loading the target mesh. Given the pose history $P_t=(T_i)_{i=1}^t$, the unvisited neighbors of the current pose form the feasible set $A_t=A(P_t)$. Dense scans provide the image and pose needed to compute $z_a$ for every $a\in A_t$. Each candidate is appended independently to the same history, so the resulting gains compare alternative next-step outcomes from a shared starting estimate. We define the signed localization gain as
\begin{equation}
 g(H_t,a)=\|\hat{x}_t-x^*\|_2-
 \left\|\frac{t\hat{x}_t+z_a}{t+1}-x^*\right\|_2 .
\end{equation}
A positive gain moves the estimate closer to L4 and a negative gain increases error. The label measures how this fixed localizer responds to a view given $H_t$. The same image can have different gains after different histories.

\subsection{Geometric scoring and online execution}
SCOUT uses geometry and pose history. Its scorer $s_\theta(P_t,a)$ takes the current pose, relative pose history, proposed displacement and orientation, and overlap with the latest and earlier slices. We project tile centers from acquired slices into the candidate plane and compute the fraction within its field of view and thickness. These features depend only on poses and probe calibration.

For every training history we subtract the mean over $A_t$ from scores and gains separately, obtaining $\tilde{s}_a$ and $\tilde{g}_a$. We scale targets by the training standard deviation $\sigma_g$ of centered gains and minimize
\begin{equation}
 \mathcal{L}(\theta)=\frac{1}{|\mathcal{H}|}\sum_{H_t\in\mathcal{H}}
 \frac{1}{|A_t|}\sum_{a\in A_t}
 \mathrm{SmoothL1}\!\left(\tilde{s}_a-\frac{\tilde{g}_a}{\sigma_g}\right).
\end{equation}
Each history contributes equally. Centering removes between-history variation in average gain while preserving the ranking within each history. Even the best motion may increase error, so zero cannot serve as a threshold for improvement.

The robot executes $a_t=\arg\max_{a\in A_t}s_\theta(P_t,a)$. It appends the new image and measured pose to $H_t$, updates $\hat{x}_{t+1}$ and uses the reached pose to update $P_t$ and the feasible set. Scanning ends at the budget or when no unvisited neighbor remains.

\section{Experiments}
\subsection{Evaluation protocol and metrics}
\noindent\textbf{Data and reuse.}
Of 12 CT-derived SonoGym anatomies~\cite{sonogym}, we used 10, 14, 15, 24, 28 and 29 for training and retrieval, 6 for validation and 4, 12, 30, 34 and 38 for evaluation. Both five-anatomy comparisons reuse this development split, 32 shared starts per anatomy and two speckle fields.

Internal cross-fitting held out (4,14,30), (6,15,34), (10,24,38) and (12,28,29) in turn, using the other nine anatomies for training, normalization and retrieval. Each held-out anatomy supplied one field and 32 shared starts. We averaged starts, fields and training seeds within anatomies, then weighted anatomies equally. Online weighting is given in Table~\ref{tab:online}. Folds share training data and all 12 anatomies participated in development, limiting inference to internal comparisons.

\noindent\textbf{Endpoints.}
The initial frame leaves five acquisitions in the six-view budget. We carry the last estimate forward on exhausted paths unless analyzing complete paths. We report mean 3D error and the fractions within 32.74 and 20\,mm (Hit@32.74\,mm and Hit@20\,mm). The exploratory larger radius is 0.75 times the median training single-view error. Level agreement is the fraction of estimates closer to L4 than to both L3 and L5 reference points.

\noindent\textbf{Implementation details.}
DINOv2-small produced 384-dimensional features ($k=5$). We scored up to 14 feasible neighbors with a network with two ReLU hidden layers trained for 30 epochs. Supplementary material details training and motion limits.

\subsection{Effect of localization-gain supervision}
\noindent\textbf{Five-anatomy development comparison} (validation-selected checkpoints).
At budget six, error fell from 47.14\,mm with contrast to 37.50\,mm with gain (Table~\ref{tab:budget}). Repeated evaluation makes this comparison descriptive.

\begin{table}[!htb]
\caption{Five-anatomy development comparison (validation-selected checkpoints). Mean L4 error at three budgets, threshold hit rate and cumulative probe motion at budget six. Bold marks column bests. Citations indicate related criteria. All policies were evaluated here.}\label{tab:budget}
\centering\footnotesize
\setlength{\tabcolsep}{0pt}
\begin{tabular*}{\linewidth}{@{\extracolsep{\fill}}lrrrrrr@{}}
\toprule
&\multicolumn{3}{c}{Error (mm) $\downarrow$} & Hit@32.74\,mm & \multicolumn{2}{c}{Motion $\downarrow$} \\
\cmidrule(lr){2-4}\cmidrule(lr){6-7}
Policy & 2 & 4 & 6 & (\%) $\uparrow$ & mm & deg \\
\midrule
Fixed order & 50.84 & 49.32 & 48.64 & 37.2 & 36.9 & \textbf{17.9}\\
Random & 50.60 & 46.12 & 44.78 & 43.4 & 31.6 & 39.6\\
Contrast~\cite{bex2002contrast} & 49.87 & 47.58 & 47.14 & 37.9 & \textbf{27.6} & 37.0\\
Uncertainty~\cite{zhang2017sensor} & 49.92 & 45.83 & 44.43 & 45.6 & 38.0 & 55.7\\
\rowcolor{scoutTint}[4pt][4pt]\textbf{SCOUT} & \textbf{47.63} & \textbf{41.46} & \textbf{37.50} & 53.3 & 34.6 & 35.7\\
\rowcolor{scoutLight}[4pt][4pt]SCOUT with dispersion blend & 47.88 & 41.55 & 37.54 & \textbf{55.0} & 34.5 & 35.6\\
\bottomrule
\end{tabular*}
\end{table}

\begin{figure}[!htb]
\centering
\includegraphics[width=\linewidth]{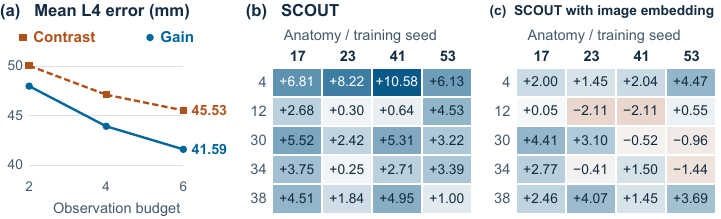}
\caption{Five-anatomy matched supervision (final epoch). (a) Mean L4 error with SCOUT inputs. (b,c) Contrast minus gain error (mm) at budget six by anatomy (rows) and seed (columns), averaged over fields and starts. Blue favors gain and orange favors contrast on a shared scale.}\label{fig:match}
\end{figure}

\noindent\textbf{Five-anatomy matched supervision (final epoch).}
We varied only the label (candidate intensity standard deviation or gain), matching architecture, histories, augmentation, batch order and four initializations. At budget six, error fell from 45.53 to 41.59\,mm, a reduction of 3.94\,mm (Fig.~\ref{fig:match}). All 20 anatomy--seed pairs favored gain. The four seeds measure training variability on the same five anatomies, fields and starts.

\noindent\textbf{12-anatomy internal cross-fitting.}
With matched inputs, gain reduced mean error from 43.39 to \textbf{40.20\,mm} at budget six, with lower error than contrast on eight anatomies and random on all 12 (Table~\ref{tab:crossfit}). SCOUT at budget three averaged 44.35\,mm versus 45.95\,mm for random at six, winning on nine anatomies. This measures observation efficiency. Time and clinical workload remain unmeasured.

\begin{table}[!htb]
\caption{12-anatomy internal cross-fitting. Mean L4 errors (mm) at budgets four and six, with sample SD across anatomy means at six. Hit and Level report hit rate and level agreement (\%) at six. References give context for our controls. Bold excludes the oracle, which sees candidate images and the target.}\label{tab:crossfit}
\centering\footnotesize
\setlength{\tabcolsep}{0pt}
\begin{tabular*}{\linewidth}{@{\extracolsep{\fill}}lrrrr@{}}
\toprule
Policy & 4 views & 6 views & Hit@20\,mm & Level\\
\midrule
Fixed order & 46.29 & $44.56\pm10.46$ & 20.3 & 46.4\\
Random & 47.19 & $45.95\pm8.24$ & 15.6 & 43.2\\
Minimum slice overlap~\cite{r902} & 46.10 & $43.55\pm7.06$ & 18.2 & 43.2\\
Plane nearest current estimate & 45.94 & $44.18\pm7.05$ & 17.2 & \textbf{47.7}\\
Atlas~\cite{atlasprior} & \textbf{40.71} & $\mathbf{37.38}\pm7.87$ & 22.9 & 46.6\\
Contrast~\cite{bex2002contrast} (geometry and history) & 45.30 & $43.39\pm8.55$ & 19.3 & 44.7\\
\rowcolor{scoutTint}[4pt][4pt]\textbf{SCOUT} & 42.78 & $40.20\pm9.68$ & 21.9 & 44.5\\
\rowcolor{scoutLight}[4pt][4pt]SCOUT with current and candidate poses & 40.93 & $37.64\pm9.00$ & \textbf{24.2} & 46.6\\
\midrule
Greedy one-step oracle (Eq.~2) & 23.12 & $19.00\pm6.74$ & 68.0 & 80.2\\
\bottomrule
\end{tabular*}
\end{table}

\subsection{History, geometry, and anatomical priors}
\noindent\textbf{Pose history and slice overlap.}
Using only current and candidate poses lowered error on 11 of 12 anatomies (mean 40.20 to 37.64\,mm). The joint ablation cannot separate the effects of history and overlap.

\noindent\textbf{Spatial prior and level agreement.}
Our Atlas baseline simplifies the anatomical prior~\cite{atlasprior} to the mean training target. Using this point to select nearby slices reduced error from 49.25\,mm for direct prediction to 37.38\,mm, the best non-oracle result. SCOUT achieved \textbf{44.5\%} level agreement.

\noindent\textbf{Image feedback and replanning.}
With image embeddings, gain supervision outperformed contrast in 14 of 20 anatomy--seed pairs (mean reduction 1.32\,mm, Fig.~\ref{fig:match}c). SCOUT followed the same routes across speckle fields. Replanning with the dispersion blend changed routes, lowering error by 0.15\,mm on one field pair and raising it by 0.02\,mm on another.

\subsection{Online execution in simulation}
A simulated KUKA arm in SonoGym/Isaac Lab rescanned anatomies 4, 12 and 30. We localized from acquired frames and measured poses. Starting sets differ across protocols, so comparisons are within rows of Table~\ref{tab:online}.

\begin{table}[!htb]
\caption{Online errors (mm) at budget six. Fixed routes weight starts equally, other rows weight anatomies equally. Atlas uses the training mean.}\label{tab:online}
\centering\small
\begin{tabular*}{\linewidth}{@{\extracolsep{\fill}}llrrr@{}}
\toprule
Execution protocol & Starts included & SCOUT & Random & Atlas~\cite{atlasprior}\\
\midrule
Fixed routes & 11 of 12 complete pairs & 30.47 & \textbf{30.18} & --\\
Rescore at reached pose & 3 paired starts & \textbf{21.57} & 23.66 & --\\
\rowcolor{scoutTint}[4pt][4pt]Main comparison & 12 shared starts & \textbf{37.07} & 46.30 & 41.77\\
\rowcolor{scoutLight}[4pt][4pt]Complete paths only & 11 of 12 complete triples & \textbf{39.26} & 46.15 & 42.67\\
\bottomrule
\end{tabular*}
\end{table}

\noindent\textbf{Execution checks.}
Fixed routes shared starting commands but could reach different poses. One SCOUT route ended at view four. On 11 complete pairs SCOUT and random gave similar errors. With rescoring at reached poses, one start drove the lower mean for SCOUT. Random minus SCOUT errors were $-1.89$, $-12.95$ and $+21.13$\,mm.

\begin{figure}[!htb]
\centering
\includegraphics[width=\linewidth]{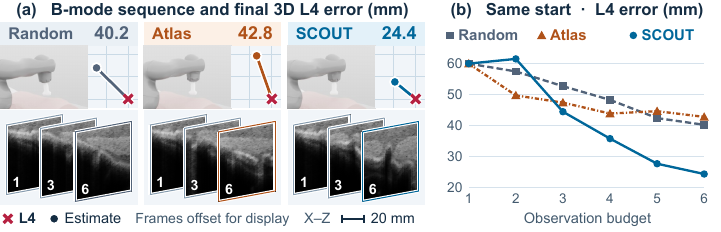}\par
\includegraphics[width=\linewidth]{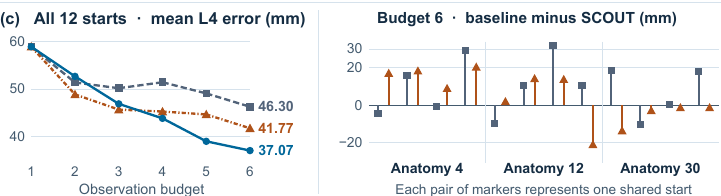}
\caption{Online simulation. (a,b) Retrospectively selected start with frames 1, 3 and 6, final X--Z offsets and 3D errors. (c) Means over 12 shared starts and paired differences at budget six. Positive values favor SCOUT over random (squares) or atlas (triangles).}\label{fig:online}
\end{figure}

\noindent\textbf{Main comparison.}
At four additional starts per anatomy, all three policies shared the initial pose and image. SCOUT averaged \textbf{37.07\,mm}, beating random (46.30\,mm) at eight starts and atlas (41.77\,mm) at seven (Fig.~\ref{fig:online}c). One random path exhausted its neighbors at view four. Carrying the last estimate forward preserved the ranking of the 11 complete triples. Atlas led in cross-fitting and SCOUT led here, but anatomy and start selection also differed. The reversal cannot be attributed to execution alone.

\subsection{Auxiliary analyses}
\noindent\textbf{Early stopping.}
To test whether estimate stability justified stopping, we applied a validation-selected rule. Stopping on small updates reduced mean acquisitions from 5.96 to 4.26 on the development split while Hit@32.74\,mm fell from 53.3\% to 50.1\%.

\noindent\textbf{Target transfer.}
To assess target specificity, we compared L4 routes with retraining at each level. Retraining reduced error from 42.33 to 40.66\,mm for L3 and 39.06 to 38.93\,mm for L5. Atlas led on both, with 39.79 and 36.89\,mm, respectively.

\noindent\textbf{Robot and phantom checks.}
Ranking frozen robot proposals~\cite{openh,sonata} tested whether scores added information beyond progress along a demonstration. The scorer chose the latest matchable endpoint at 58 of 59 positions. We tested measurement stability on tracked N-wire data~\cite{plus}. The reference shift after refitting (0.262\,mm) exceeded the error gap between policies (0.013\,mm). Neither check established a policy advantage.

\section{Conclusion}
SCOUT uses offline replay to measure how each candidate view changes a fixed localizer's error. These gains supervise a scorer that ranks motions from pose geometry before acquisition. In internal cross-fitting over 12 simulated anatomies, gain supervision reduced mean L4 error from 43.39 to 40.20\,mm relative to contrast. Atlas guidance achieved lower error than SCOUT in cross-fitting, whereas SCOUT had the lowest mean error at 12 shared starts in online simulation. These results support gain supervision for coarse localization. Level agreement was only 44.5\% in cross-fitting. Independent tracked lumbar scans with registered targets are needed to assess whether the selected views reliably distinguish L4 from adjacent vertebrae.

\bibliographystyle{splncs04}
\bibliography{refs}

\clearpage
\setcounter{page}{1}
\renewcommand{\thepage}{S\arabic{page}}
\setcounter{table}{0}
\renewcommand{\thetable}{S\arabic{table}}
\section*{SCOUT supplementary material}
\small
\subsection*{S1 \quad Implementation details}
\noindent\textbf{Sampling and training.}
We used a five-voxel lattice, 0.16\,rad heading increments, motion limits of 12\,mm and $25^\circ$, and a $\pm5$\,mm slab. We excluded duplicate poses and infeasible edges. AdamW ($10^{-3}$) trained the network (padded history, 128 and 64 hidden units). Each epoch transformed coordinates per anatomy by up to 50\,mm and $30^\circ$.

In development, 100 random walks per training anatomy yielded 2,992 distinct histories of one to five views and 32,304 candidate labels. We used batches of 48 and three initializations. Checkpoint selection maximized within-history validation correlation with equal weight on original and transformed coordinates. SCOUT and random completed six views in 98.8\% and 99.4\% of episodes.

Five-anatomy matched supervision used batches of 96, the final epoch and seeds 17, 23, 41 and 53. We zeroed image channels in the pose-only arm to match width. Each arm standardized its centered targets on training data. Cross-fitting used 80 walks per training anatomy, batches of 96, the final epoch and seeds 17 and 23. We drew starts uniformly without replacement from non-isolated nodes.

\noindent\textbf{Controls.}
Fixed order takes the first feasible action and random samples uniformly. Uncertainty maximizes the predicted drop in the square root of the positional covariance trace using rotated training residuals and downweighting redundant poses. The greedy oracle maximizes the measured one-step gain.

\begin{table}[!htb]
\caption{12-anatomy internal cross-fitting. Mean L4 error (mm) at budget six. Poses denotes SCOUT with current and candidate poses. Atlas selects views, while the prior predicts the training mean without scanning.}
\centering\footnotesize
\begin{tabular*}{\linewidth}{@{\extracolsep{\fill}}lrrrrrr@{}}
\toprule
Anatomy & Contrast~\cite{bex2002contrast} & SCOUT & Poses & Random & Atlas~\cite{atlasprior} & Prior\\
\midrule
4 & 37.93 & 35.30 & 34.94 & 39.56 & 36.56 & 67.04\\
6 & 53.76 & 54.21 & 55.24 & 54.43 & 52.85 & 64.03\\
10 & 35.98 & 32.73 & 31.45 & 42.81 & 35.23 & 31.06\\
12 & 42.27 & 39.05 & 38.38 & 47.44 & 36.59 & 69.60\\
14 & 56.05 & 57.56 & 50.84 & 59.90 & 47.48 & 39.31\\
15 & 41.98 & 35.13 & 32.88 & 38.76 & 31.49 & 13.83\\
24 & 60.35 & 52.30 & 46.32 & 60.60 & 45.16 & 67.95\\
28 & 36.82 & 36.85 & 36.08 & 39.85 & 34.34 & 67.29\\
29 & 36.23 & 34.49 & 28.25 & 42.34 & 32.86 & 35.83\\
30 & 43.71 & 43.82 & 38.65 & 46.69 & 38.35 & 45.76\\
34 & 36.50 & 26.40 & 25.24 & 35.75 & 23.31 & 48.54\\
38 & 39.04 & 34.56 & 33.44 & 43.32 & 34.29 & 40.73\\
\bottomrule
\end{tabular*}
\end{table}

\noindent\textbf{Rounding.}
The displayed means differ by $43.39-40.20=3.19$\,mm. The unrounded paired mean is $3.18446$\,mm (sample SD 3.64\,mm).

\noindent\textbf{Earlier videos.}
S1 shows a retrospectively selected fixed route. S2--S6 show the online case, all starts, motion, features and supervision.

\clearpage
\subsection*{S2 \quad Online execution and auxiliary checks}
\noindent\textbf{Starting poses.}
Before examining outcomes, we took positions 1, 9, 17 and 25 from 32 sorted shared node IDs per anatomy for fixed routes (first field, seed 17). The reached-pose check used the first start per anatomy. The main comparison used positions 4, 12, 20 and 28. The order below matches Fig.~3c. The example in Fig.~3a,b is anatomy 4, node 721.

\begin{table}[!htb]
\caption{Online simulation at 12 shared starting poses. L4 error (mm) at budget six. Positive paired differences favor SCOUT. $^*$Last estimate carried from view four.}
\centering\footnotesize
\setlength{\tabcolsep}{2pt}
\begin{tabular*}{\linewidth}{@{\extracolsep{\fill}}lrrrrrr@{}}
\toprule
Anatomy & Node & SCOUT & Random & Atlas~\cite{atlasprior} & Random $-$ SCOUT & Atlas $-$ SCOUT\\
\midrule
4 & 238 & 20.32 & 16.08 & 37.48 & $-4.24$ & $+17.17$\\
4 & 721 & 24.35 & 40.22 & 42.77 & $+15.87$ & $+18.42$\\
4 & 1229 & 53.34 & 52.57 & 62.42 & $-0.77$ & $+9.08$\\
4 & 2016 & 62.60 & 91.75 & 83.11 & $+29.15$ & $+20.51$\\
12 & 310 & 22.83 & 13.25 & 24.93 & $-9.58$ & $+2.09$\\
12 & 651 & 37.06 & 47.70 & 51.41 & $+10.64$ & $+14.35$\\
12 & 1015 & 24.92 & 56.81$^*$ & 38.83 & $+31.88$ & $+13.91$\\
12 & 1881 & 93.57 & 104.26 & 72.75 & $+10.69$ & $-20.82$\\
30 & 338 & 27.78 & 46.48 & 14.32 & $+18.71$ & $-13.46$\\
30 & 967 & 28.18 & 18.17 & 25.48 & $-10.00$ & $-2.69$\\
30 & 1666 & 17.03 & 17.40 & 15.90 & $+0.37$ & $-1.13$\\
30 & 2129 & 32.90 & 50.85 & 31.79 & $+17.95$ & $-1.12$\\
\bottomrule
\end{tabular*}
\end{table}

\noindent\textbf{Stopping and replanning.}
Validation selected an 8\,mm update threshold from view three. For the dispersion blend, the weight on coverage of retrieved hypotheses rose from zero to a validation-selected 0.25 between the 25th and 90th percentiles of training spread at each history length. We replayed the first field's route in a second field and compared it with replanning there, then reversed the fields. Replanning changed 17.3\% of routes (37.69 to 37.54\,mm) and 18.8\% on a second field pair (37.52 to 37.54\,mm).

\begin{table}[!htb]
\caption{Target transfer at budget six (mm). We rebuilt offsets and labels for each target using the same folds and starts.}
\centering\small
\begin{tabular*}{\linewidth}{@{\extracolsep{\fill}}lrrrr@{}}
\toprule
Target & Reused L4 routes & Retrained SCOUT & Random & Atlas~\cite{atlasprior}\\
\midrule
L3 & 42.33 & 40.66 & 48.66 & 39.79\\
L5 & 39.06 & 38.93 & 44.15 & 36.89\\
\bottomrule
\end{tabular*}
\end{table}

\noindent\textbf{Robot proposals and phantom.}
On two phantom demonstrations we ranked matchable GR00T-H/SonATA endpoints at steps 1, 4, 8, 16, 32 and 50. One-step progress toward the demonstration endpoint averaged 5.29\,mm for the scorer and 5.31\,mm for the latest matchable endpoint. On a second tracked PLUS N-wire sweep (32 starts), the phantom-specific scorer and random yielded 0.396 and 0.383\,mm. Reference refitting shifted the target by 0.262\,mm.

\clearpage
\setcounter{figure}{0}
\renewcommand{\thefigure}{S\arabic{figure}}
\subsection*{S3 \quad Paired online scans}
\begin{figure}[!h]
\centering
\includegraphics[page=1,width=\linewidth]{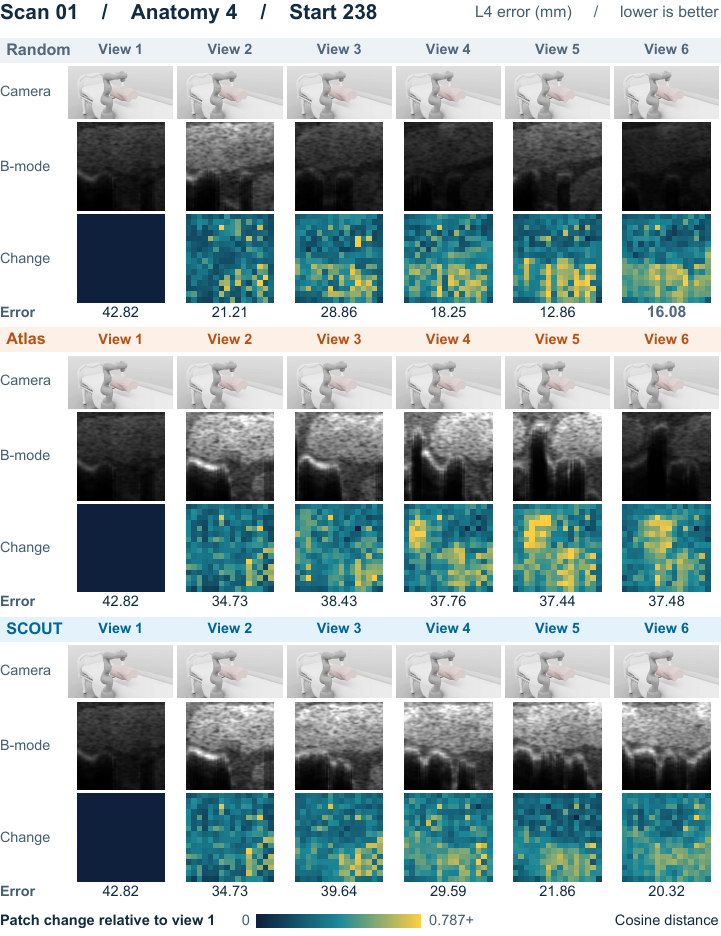}
\caption{\textbf{Anatomy 4, start 238.} Random had the lowest final error (16.08\,mm). Scans 01--12 cover all shared starts. Each column is a video keyframe. The B-mode crop and patch cosine distance from the first view share a grid, which can cover different tissue as the probe moves. }\end{figure}
\clearpage
\begin{figure}[!h]
\centering
\includegraphics[page=2,width=\linewidth]{SCOUT_sequences.pdf}
\caption{\textbf{Anatomy 4, start 721.} SCOUT had the lowest final error (24.35\,mm). Rows show robot motion, the B-mode input and feature change from view one. The shared scale clips DINOv2 patch distances at the pooled 99th percentile. These changes do not measure gain.}\end{figure}
\clearpage
\begin{figure}[!h]
\centering
\includegraphics[page=3,width=\linewidth]{SCOUT_sequences.pdf}
\caption{\textbf{Anatomy 4, start 1229.} Random had the lowest final error (52.57\,mm). Rows show robot motion, the B-mode input and feature change from view one. The shared scale clips DINOv2 patch distances at the pooled 99th percentile. These changes do not measure gain.}\end{figure}
\clearpage
\begin{figure}[!h]
\centering
\includegraphics[page=4,width=\linewidth]{SCOUT_sequences.pdf}
\caption{\textbf{Anatomy 4, start 2016.} SCOUT had the lowest final error (62.60\,mm). Rows show robot motion, the B-mode input and feature change from view one. The shared scale clips DINOv2 patch distances at the pooled 99th percentile. These changes do not measure gain.}\end{figure}
\clearpage
\begin{figure}[!h]
\centering
\includegraphics[page=5,width=\linewidth]{SCOUT_sequences.pdf}
\caption{\textbf{Anatomy 12, start 310.} Random had the lowest final error (13.25\,mm). Rows show robot motion, the B-mode input and feature change from view one. The shared scale clips DINOv2 patch distances at the pooled 99th percentile. These changes do not measure gain.}\end{figure}
\clearpage
\begin{figure}[!h]
\centering
\includegraphics[page=6,width=\linewidth]{SCOUT_sequences.pdf}
\caption{\textbf{Anatomy 12, start 651.} SCOUT had the lowest final error (37.06\,mm). Rows show robot motion, the B-mode input and feature change from view one. The shared scale clips DINOv2 patch distances at the pooled 99th percentile. These changes do not measure gain.}\end{figure}
\clearpage
\begin{figure}[!h]
\centering
\includegraphics[page=7,width=\linewidth]{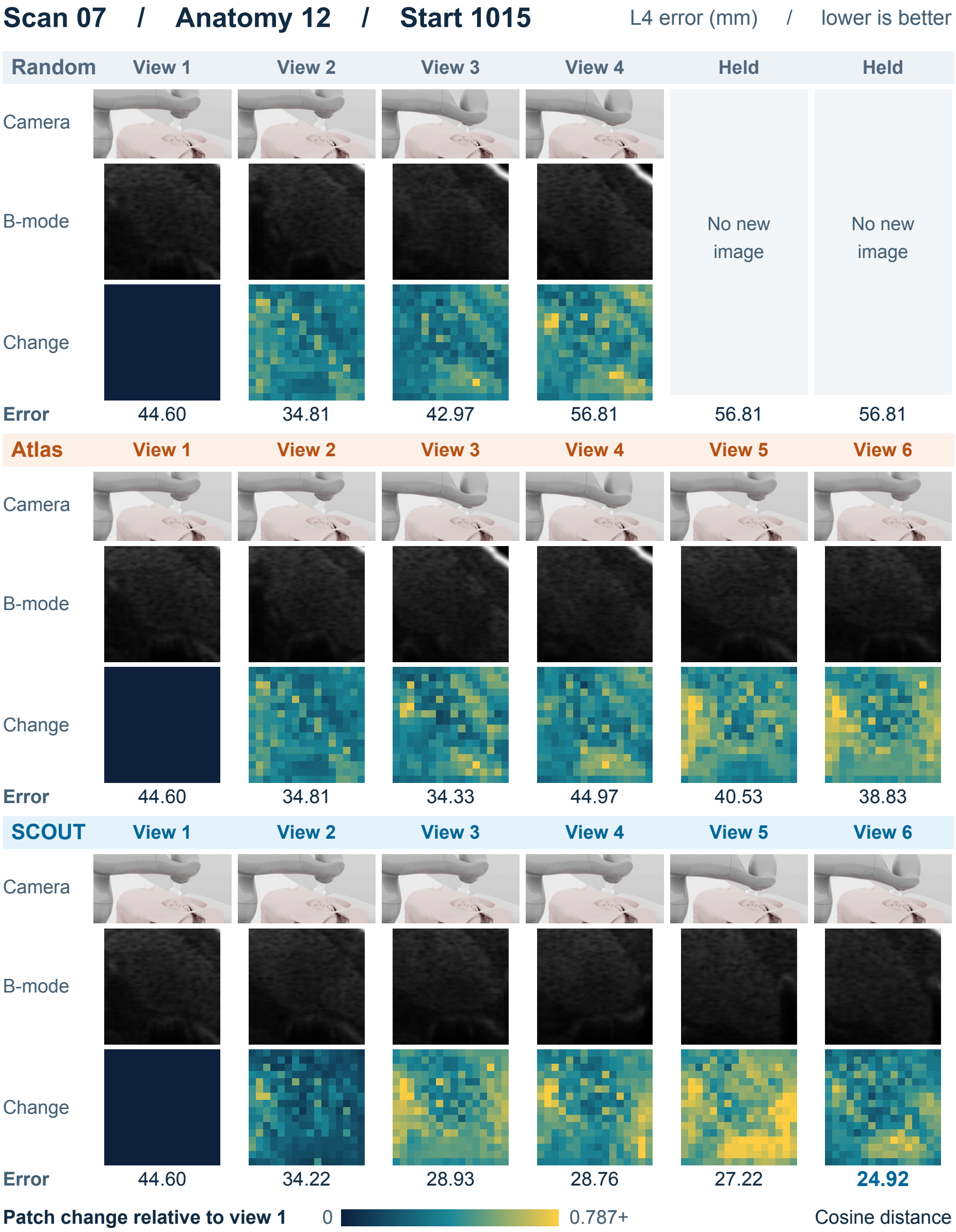}
\caption{\textbf{Anatomy 12, start 1015.} SCOUT had the lowest final error (24.92\,mm). Random exhausted its neighbors at view four. The last estimate carries forward. Rows show robot motion, the B-mode input and feature change from view one. The shared scale clips DINOv2 patch distances at the pooled 99th percentile. These changes do not measure gain.}\end{figure}
\clearpage
\begin{figure}[!h]
\centering
\includegraphics[page=8,width=\linewidth]{SCOUT_sequences.pdf}
\caption{\textbf{Anatomy 12, start 1881.} Atlas had the lowest final error (72.75\,mm). Rows show robot motion, the B-mode input and feature change from view one. The shared scale clips DINOv2 patch distances at the pooled 99th percentile. These changes do not measure gain.}\end{figure}
\clearpage
\begin{figure}[!h]
\centering
\includegraphics[page=9,width=\linewidth]{SCOUT_sequences.pdf}
\caption{\textbf{Anatomy 30, start 338.} Atlas had the lowest final error (14.32\,mm). Rows show robot motion, the B-mode input and feature change from view one. The shared scale clips DINOv2 patch distances at the pooled 99th percentile. These changes do not measure gain.}\end{figure}
\clearpage
\begin{figure}[!h]
\centering
\includegraphics[page=10,width=\linewidth]{SCOUT_sequences.pdf}
\caption{\textbf{Anatomy 30, start 967.} Random had the lowest final error (18.17\,mm). Rows show robot motion, the B-mode input and feature change from view one. The shared scale clips DINOv2 patch distances at the pooled 99th percentile. These changes do not measure gain.}\end{figure}
\clearpage
\begin{figure}[!h]
\centering
\includegraphics[page=11,width=\linewidth]{SCOUT_sequences.pdf}
\caption{\textbf{Anatomy 30, start 1666.} Atlas had the lowest final error (15.90\,mm). Rows show robot motion, the B-mode input and feature change from view one. The shared scale clips DINOv2 patch distances at the pooled 99th percentile. These changes do not measure gain.}\end{figure}
\clearpage
\begin{figure}[!h]
\centering
\includegraphics[page=12,width=\linewidth]{SCOUT_sequences.pdf}
\caption{\textbf{Anatomy 30, start 2129.} Atlas had the lowest final error (31.79\,mm). Rows show robot motion, the B-mode input and feature change from view one. The shared scale clips DINOv2 patch distances at the pooled 99th percentile. These changes do not measure gain.}\end{figure}
\clearpage
\end{document}